# From Side-by-Side Accompaniment to Wheelchair Pushing: A Cross-Domain Risk and Autonomy Assessment of Assistive Humanoids

Yuan Liu
*Faculty of Engineering*
*McMaster University*
Hamilton, ON, Canada
liu2697@mcmaster.ca

Hongyan Chang
*Faculty of Engineering*
*McMaster University*
Hamilton, ON, Canada
changh58@mcmaster.ca

Haohan Li
*Faculty of Engineering*
*McMaster University*
Hamilton, ON, Canada
li69@mcmaster.ca

Shiyu Chen
*Faculty of Engineering*
*McMaster University*
Hamilton, ON, Canada
chens445@mcmaster.ca

Brian Baetz
*Faculty of Engineering*
*McMaster University*
Hamilton, ON, Canada
baetz@mcmaster.ca

Zhen Gao
*Faculty of Engineering*
*McMaster University*
Hamilton, ON, Canada
gaozhen@mcmaster.ca

***Abstract*—Humanoid robots are increasingly considered for older-adult care, but their value depends on how they support everyday activities without compromising safety, personal choice, or human relationships. This study uses a focused critical literature review and two constructed scenarios to examine mobility assistance: non-contact indoor accompaniment for an older adult who walks independently (Scenario A), and a humanoid robot pushing an occupied wheelchair, along an indoor to outdoor route (Scenario B). Both are assessed through six shared dimensions: care needs and control over movement; safety, failure modes and human intervention; autonomy, consent and dignity; privacy, equity and social impact; caregiver workload and cost; and technical maturity and strength of evidence. The comparison identifies different levels of risk and readiness. Indoor accompaniment may justify a restricted, supervised study only after tracking, interruption handling, stopping behavior and access to staff have been tested. Wheelchair pushing adds coupled physical dynamics, braking constraints and potentially severe consequences if control is lost; the evidence reviewed does not establish safe unsupervised outdoor operation. Across both scenarios, successful assistance requires practical user control, acceptable alternatives, dependable recovery procedures and clear institutional accountability. We therefore recommend staged evaluation using measures of safe recovery, participation, user choice, staff workload and total service cost rather than task completion alone.**

## I. INTRODUCTION

Mobility assistance is an important part of daily care because reaching an activity, a meal or another person can support participation and independence. Humanoid robots have been proposed as a way to make some assistance available when staff are occupied, while research on social robots also raises questions about their effects on caregivers and relationships with older adults [1]. Yet the ability to move through a corridor or perform a physical task is not, by itself, evidence that a robot provides good care. Evaluation must consider the person's experience, the surrounding care arrangements and what happens when the planned journey changes.

A care-centered perspective treats the older adult as a participant in decisions rather than a passive destination for a service. It asks whether assistance respects preferences, dignity, privacy and the relationships through which care is normally provided [2]. Earlier ethical analysis of elder-care robots similarly identified concerns about reduced human contact, unwanted monitoring and constraints on freedom or control [3]. These issues are particularly relevant to mobility services because the person may need to stop, change direction, refuse assistance or ask a familiar caregiver to take over. A robot's response to such choices is therefore part of its performance, not an incidental feature.

This study examines two applications with different kinds of physical involvement. In Scenario A, a humanoid guides and walks alongside an older adult on a defined indoor route, without bearing their weight or providing fall protection. Research on human-aware navigation, side-by-side accompaniment and guided walking provides evidence about selected components of this task [4], [5], [6], [7]. In Scenario B, the robot pushes a wheelchair carrying an older adult along a route from indoors to outdoors. Physical coupling adds braking and tipping risks, while the transition outdoors changes in terrain and obstacles. An indoor wheelchair-pushing prototype provides useful lessons, but it cannot establish the safety of the complete outdoor service [8].

Our objective is to compare what each service could offer, which failures would matter most and what evidence would be required before real-world deployment. We use a focused literature review and scenario-based analysis rather than new experiments or a new dataset. Section II introduces the care and autonomy framework; Section III defines six common evaluation dimensions; Sections IV and V analyze the two scenarios; Section VI compares their implications; and Section VII draws an overall conclusion. Throughout, we distinguish findings reported in the literature from design proposals and from outcomes that have not yet been demonstrated.

## II. THEORETICAL FRAMEWORK AND EVIDENCE REVIEW

### *A. Care as a Practice*

In this study, we examine mobility assistance as part of everyday care. We consider how the robot responds to an older adult's needs during a journey and how staff remain involved when help is required. For example, an older adult may pause to speak with someone or decide to take a different route. These situations require the service to accommodate personal choices while maintaining safe movement. Our analysis therefore considers the robot's actions together with the older adult's experience and the support available.

Reaching a destination is one part of the journey. The older adult’s choices and interactions along the way also matter. Some older adults may prefer robotic assistance because they value privacy or want to avoid waiting for help. Others may appreciate walking with a familiar caregiver and having a conversation. The appropriate arrangement therefore depends on the person's needs and preferences. Neither human nor robotic assistance should be assumed to suit every journey.

### *B. Autonomy and Control over Movement*

For this analysis, we distinguish physical control from decision authority. Physical control refers to supplying or limiting movement. Decision authority concerns who chooses the destination, sets the pace and decides when to stop or continue. These concepts help us examine both how assistance is provided and how much influence the older adult retains over the journey.

Receiving assistance does not necessarily mean giving up control. The relevant question is whether the older adult can direct the service and change their mind during its use. For example, an interface may allow the older adult to request a pause, but that option has little practical value if the robot does not respond or resumes movement without confirmation. We therefore assess autonomy through the relationship between the person's request and the system's actual behavior. The evaluation considers whether instructions are understood, whether changes are respected and whether the older adult can recognize the limits of the service.

Choice also depends on what happens outside the interaction with the robot. If declining robotic assistance means missing an activity because no alternative is available, refusal carries a practical cost. Our analysis therefore considers the controls provided by the robot together with the wider arrangements for human assistance and continued access to activities.

### *C. Evidence Relevant to Mobility Assistance*

Care-centered design provides a basis for examining a robot within the care activity, relationships and responsibilities in which it will be used [2]. Sharkey and Sharkey [3] also identify concerns about human contact, privacy, freedom, control and infantilising interaction. These works help identify questions for our analysis. They do not show that every older adult will experience the same benefits or harms.

The technical literature offers more limited, task-specific evidence. Human-aware navigation research considers comfort and social constraints as well as collision avoidance [4]. Ferrer et al. [5] study side-by-side accompaniment, Wu et al. [6] examine relative-position control, and Zhao et al. [7] report on gait monitoring during robot-guided walking with older adults. Each addresses part of a mobility service, but the platforms, sensing methods and settings differ. Section IV examines what these findings can support in the proposed indoor scenario.

External wheelchair pushing adds a mechanical connection that guidance alone does not require. In HoLLiECares, Schneider et al. [8] report difficulties transferring planned wheelchair motion to the physical robot. Tests with a lighter mannequin damaged the custom grippers and were stopped early. This is evidence about an indoor prototype, not an outdoor passenger trial. It illustrates why successful navigation software cannot establish the reliability of the complete robot–wheelchair system.

Taken together, these sources suggest a gap between demonstrating a useful function and establishing a dependable care service. Our analysis focuses on that gap: how older adults retain meaningful choice, how interruptions are handled and what support must remain available. Section III uses these questions to define a common framework for evaluating the two scenarios.

## III. METHODOLOGY AND COMMON EVALUATION FRAMEWORK

### *A. Study Design*

This study uses a focused critical literature review and two constructed scenarios. We draw on literature already collected for the project and additional searches on side-by-side navigation, guided walking with older adults, autonomous wheelchairs, external wheelchair pushing and care ethics. The published scope of ISO 13482:2014 provides context for the safety of personal care robots [9].

Scenario A concerns non-contact indoor guidance and walking alongside an older adult. Scenario B concerns a humanoid robot pushing an occupied wheelchair, along an indoor to outdoor route. Indoor wheelchair studies and examples from autonomous driving are used only to examine relevant mechanisms. They do not validate outdoor wheelchair operation. Our analysis draws on published findings and incident reports. We did not collect new data or reanalyze raw datasets.

### *B. Common Evaluation Framework*

Table I defines the dimensions used to assess both scenarios. These dimensions connect the purpose of assistance with safety, personal choice, social effects and the resources needed to provide the service. Using the same questions helps make the comparison consistent, even though the two tasks involve different technical requirements.

### *C. Scenario Analysis Procedure*

The analysis begins with the care goal, the conditions under which the service would operate and the available alternatives. We then describe a typical journey and a foreseeable interruption. For each interruption, we examine what could cause it, how it would affect the older adult and what response would be needed. This includes identifying the role of staff and the evidence still required to support the proposed response.

TABLE I. COMMON EVALUATION DIMENSIONS

| Dimension | Question asked in both scenarios | Evidence or proposed observations |
| --- | --- | --- |
| Care needs and control over movement | What activity does the service help the older adult reach, and who controls movement? | Chosen destinations, access to activities, available alternatives and decisions about direction, pace and stopping. |
| Safety, failure modes and human intervention | What could fail, who could be harmed, and how would assistance be restored? | Causes of failure, event severity, operating exposure, stopping behavior and the help needed to recover. |
| Autonomy, consent and dignity | Can the older adult understand, change, pause or refuse the service? | Understanding of the service, usable controls, unwanted overrides and access to assistance after refusal. |
| Privacy, equity and social impact | Whose information is collected, who may be excluded, and how are human relationships affected? | Data collection and access, reasons for exclusion, participation in activities and meaningful human contact. |
| Caregiver workload and cost | What work is reduced, added or transferred, and what does the complete service cost? | Preparation, supervision, interruptions, recovery, maintenance and service availability. |
| Technical maturity and strength of evidence | What has been tested, with which people, platform and conditions? | Study design, duration, amount of use, reported failures and relevance to the proposed scenario. |

Fig. 1 shows the proposed workflow used to structure the analysis, from choosing a destination to responding to an interruption and deciding whether to resume the journey.

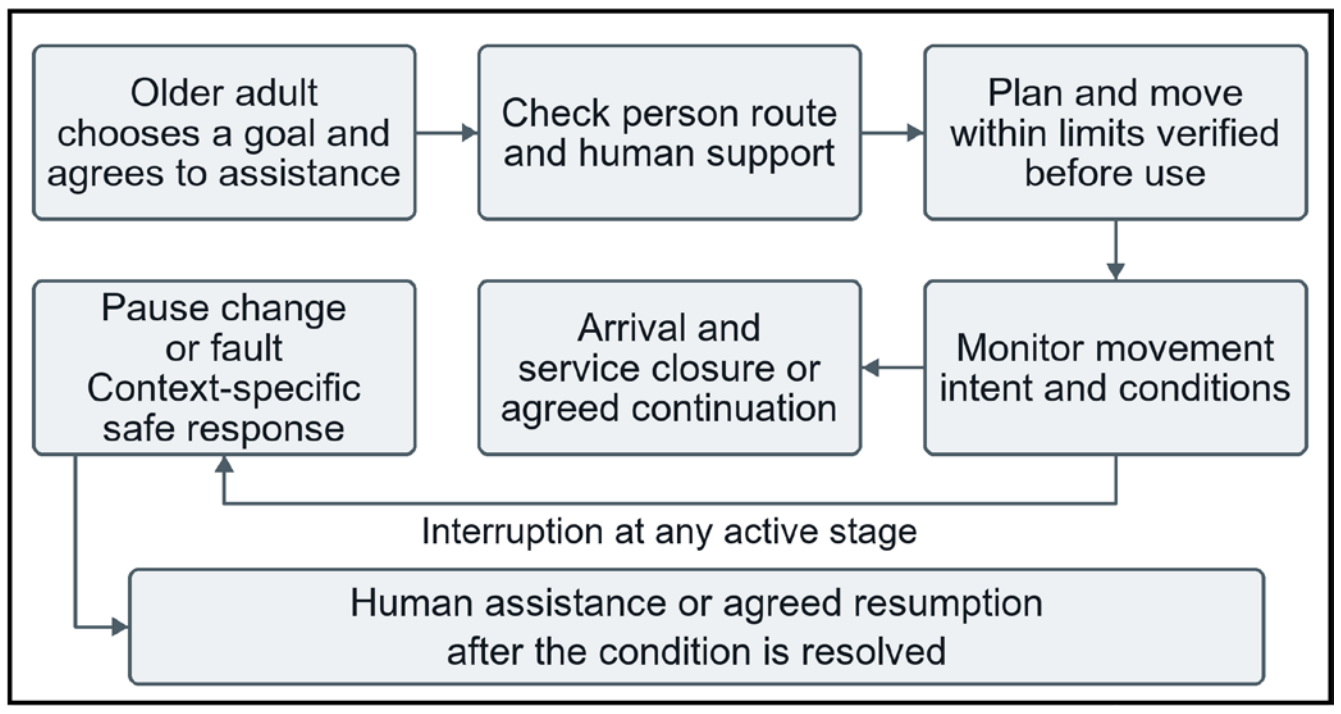

Fig. 1. Proposed shared workflow

## IV. SCENARIO A: INDOOR NAVIGATION AND WALKING ALONGSIDE - MEDIUM RISK

### *A. Care Needs and Operating Boundaries*

Consider an older adult who wants to travel from their room to an activity area. The robot can provide route guidance, optional conversation, and a way to request staff assistance. The older adult walks independently. The robot is not designed to carry weight, provide physical support for balance, or prevent falls.

The proposed setting is a mapped indoor area with level routes and enough space for the older adult and the robot. Suitable stopping locations and staff assistance must also be available. Stairs, lifts that have not been assessed for this use, emergency evacuation and outdoor paths are excluded. These boundary conditions define the scope of our analysis, rather than the verified functional characteristics of a specific product. The expected benefit is greater access to activities at a time the older adult chooses. Travel time is only one consideration. Walking at a comfortable pace and being able to pause along the way also matter.

To assess this benefit, we would compare the service with appropriate human accompaniment, a compact mobile guide and accessible wayfinding aids. Body movements or conversational interactions of humanoid robots may make guidance information easier to understand, but this advantage still needs to be supported by evidence. The comparison should establish whether these features improve the older adult's experience enough to justify their added complexity. A task that requires a moving platform does not necessarily require arms, legs or a humanlike appearance.

### *B. Accompaniment Workflow and Technical Requirements*

Before departure, the robot explains its role, confirms the destination and establishes how the older adult will request a pause or stop. The service also checks route availability and identifies the staff contact for assistance. During the journey, the robot maintains an agreed position and adjusts to the pace of the older adult. A narrow doorway may require a pause or a change in formation. At arrival, the robot confirms that accompaniment has ended and stops any optional recording. This workflow depends on coordination between localization, obstacle detection, person tracking, route planning and communication [5], [6].

Another challenge is person tracking. Losing sight of the older adult and mistakenly following another person require different responses. The robot should recognize uncertainty before continuing to move. Even accurate tracking, however, does not establish the older adult's intention. A pause may indicate fatigue, a change of destination or a wish to speak with a friend. Where these possibilities would lead to different actions, a brief confirmation may be needed.

We propose separating conversational output from the control of movement. A language interface can help the older adult express a request, while a local controller enforces tested movement limits and handles stop commands. This arrangement still requires testing across the complete system, including communication delays, sensor faults and conflicting instructions. Its safety cannot be established from the design alone. Voice interaction should remain optional. An alternative input method must be available and usable for older adults who find speech-based controls difficult.

### *C. Safety, Failure Modes and Human Intervention*

Consider what happens when the older adult stops in a narrow corridor to speak with a friend. A robot focused on reaching the destination may continue ahead, repeatedly ask the person to follow, or move into the space needed by their walking aid. Stopping suddenly in front of the older adult could also create a hazard. The response therefore depends on the position of the robot, the movement of people nearby and the space available for stopping [4], [5].

We propose testing whether the robot can slow down predictably and stop without obstructing the older adult, their walking aid or passing traffic. It should then wait for the older adult's signal before continuing. If there is not enough room, the robot should explain the problem and request help when necessary. An ordinary conversation should not automatically trigger a staff call.

The response also depends on whether staff can reach the older adult when help is needed. A designated staff member must receive the alert, understand its urgency, locate the older adult and provide the required help. Watching a video feed does not make physical assistance immediately available. Response time will depend on the event, and several calls at once may exceed staff capacity. Table II summarizes how we would test staff response alongside other safeguards.

TABLE II. PROPOSED SAFEGUARDS AND RECOVERY CHECKS FOR INDOOR ACCOMPANIMENT

| Potential failure | Preventive measure | Response and responsibility | Evidence to collect |
| --- | --- | --- | --- |
| The robot loses track of the older adult or follows the wrong person. | Detect tracking loss and verify identity before following again. | The robot stops clear of the path. The older adult confirms whether to continue. Staff assist if needed. | Test blocked views and people crossing the path. Record tracking errors and time to restore contact. |
| The hallway becomes crowded or the older adult changes pace suddenly. | Adjust speed and position to leave room for the older adult and their walking aid. | The robot slows or gives way. Staff assist if the route remains blocked. | Measure clearance at doorways and when passing others. Record abrupt stops or forced changes in pace or direction. |
| The robot resumes movement before the older adult is ready. | Provide an accessible stop control and require confirmation before resuming. | The robot waits for confirmation. Staff respond if help is requested. | Record unintended restarts and test the controls with users who have different communication needs. |
| An alert goes unanswered or staff cannot respond promptly. | Assign a primary and backup responder before each trip. | The assigned responder acknowledges the alert and assists. The manager pauses new trips if staffing is insufficient. | Test simultaneous alerts. Record missed alerts, time to staff arrival and time to restore assistance. |

### *D. Autonomy, Consent and Dignity*

In the corridor example, stopping to speak with a friend is part of the older adult's social life. Treating that pause as a disruption to the robot's schedule would undermine the purpose of accompaniment. The older adult should decide whether and when to continue, while the robot explains any limits on what it can safely do [2], [3]. If the robot cannot support a particular route, this does not give it authority to prevent the person from reaching the destination through another suitable arrangement.

Consent should cover what the robot does, what it records, how to pause the service and what happens if the person declines it. Agreement before departure should not be treated as permission for every later instruction or destination.

Some situations will require human judgement. Questions about decision-making capacity or immediate danger cannot be resolved simply from a slow response, a repeated request or an inferred emotion. At the same time, an older adult may prefer clear prompts and a predictable routine. Such support can respect autonomy when the person understands the arrangement, can change it and has a practical choice about using it.

Dignity is also expressed through ordinary interaction. The robot should address the older adult directly, avoid childish praise and check whether conversation is welcome. These recommendations follow from our scenario analysis and care ethics [2], but their suitability should be discussed with the people expected to use the service.

### *E. Privacy, Equity, and Social Impact*

The information needed for navigation can also reveal where a person goes, their daily routine and whom they meet [3]. We propose processing navigation data locally where feasible and keeping optional conversation recordings separate from necessary motion sensing. Identifiable information should be retained only for specified purposes. Other people in the corridor also need consideration: an older adult's agreement to use the robot does not settle what information may be collected about those nearby. The evaluation must also make clear who the service cannot support.

A system tested mainly with confident speakers and steady walkers may perform differently for older adults with hearing difficulties, different walking patterns, walking aids or other language needs. These differences should be visible in the study results and in claims about who could benefit. Defining the robot's limits is necessary, but it is only part of the equity question. The care provider must also consider whether people outside those limits have adequate alternatives.

Social benefits depend on how the service is used. A robot could help an older adult reach friends or attend a group activity. It could also replace a shared walk with a caregiver [3]. We therefore propose examining participation in chosen activities, changes in meaningful human contact and the older adult's preferences. Time spent talking to the robot cannot substitute for these measures. Successful navigation alone does not demonstrate reduced loneliness or stronger relationships.

### *F. Caregiver Workload and Cost*

Caregiver workload includes preparing the robot, explaining its use, checking routes, monitoring journeys and responding to interruptions. A robot may reduce the time spent accompanying someone continuously while creating more short, unpredictable requests for help. Even when total staff time remains similar, these interruptions can disrupt other care tasks. A systematic review also identifies caregiver workload and interactions with older adults as important outcomes to evaluate [1].

We propose measuring staff time per supported journey and total demand during a shift, with initial training recorded separately from routine operation. Comparisons should involve older adults with similar support needs and account for differences in availability, supervision and assistance. The results also need careful interpretation. If longer service hours allow much older adults to attend activities, total staff time may increase even though access has improved. Conversely, a lower cost per trip may reflect less personal support. Reporting cost together with service use and access would help distinguish these possibilities.

The financial assessment should include purchase, maintenance, facility changes, support contracts, downtime and replacement. We do not have a cost-effectiveness estimate for this configuration, so the evidence does not support a recommendation to reduce staffing. The initial question is whether the service offers a valued improvement at an acceptable total cost, including the human assistance it still requires.

### *G. Governance and Conditions for Use*

Before any pilot, the provider would need to approve the intended users, routes, stopping locations, operating hours and available assistance. Each journey should begin only when those conditions are met. Safety requirements for personal care robots also provide a relevant standards context [9]. We propose assigning a service owner who can pause operation, review incidents and ensure that requested trips still have an acceptable alternative when the robot is unavailable. This is an operational responsibility, not a claim that one organization automatically bears every form of legal liability.

Our proposed governance arrangements turn these general concerns into reviewable responsibilities. The provider would record route approvals and user instructions, name the person responding to alerts, define who may access stored information and review failures before restarting an affected service. Software changes, altered routes or expanded user groups would require reassessment. Incident records should include repeated refusals and prolonged interruptions as well as injuries, because loss of access can reveal a service problem before physical harm occurs.

The provider should also review whether supposedly temporary supervision has become permanent. If routine operation still depends on continuous human accompaniment, the expected benefit needs to be reconsidered. That outcome would be useful evidence about the design, rather than a reason to hide the additional work.

### *H. Scenario Findings and Next Steps*

Scenario A could be investigated in stages, beginning with defined users and indoor routes after component and fault testing. Its main potential benefit is helping older adults reach chosen activities with less need for continuous human accompaniment. The central question is whether that benefit remains when the journey changes. For example, when the older adult pauses, changes direction or no longer wants assistance.

Before a supported user study, the system should demonstrate appropriate responses to tracking loss, crowding, pauses and communication failures. A workable arrangement for human assistance is equally necessary. Later evaluation should compare the humanoid with a mobile guide offering similar functions and with appropriate usual care. If all forms of assistance improve access, that result would support providing assistance, but would not establish that a humanlike body caused the improvement. For this service, claims about unsupervised safety, fall prevention, reduced loneliness and staffing savings still require direct evidence.

Our main analytical contribution is to assess recovery as part of successful assistance. A system may stop without injury yet leave the older adult waiting long enough to miss the activity or transfer an unplanned burden to staff. We therefore propose evaluating safe movement, the older adult’s practical control and continuity of assistance together. This extends the comparison beyond whether a robot completes its programmed route. A second implication is that conservative behavior redistributes costs rather than simply removing risk. The next study should examine who waits, who is repeatedly excluded and who provides the extra help.

## V. Scenario B: Humanoid Robot Pushing a Wheelchair (Indoor-to-outdoor) - High Risk

Unlike the non-contact indoor accompaniment examined in Scenario A, Scenario B introduces direct physical coupling between the robot and an occupied wheelchair, extending from structured indoor corridors to outdoor courtyards and pedestrian walkways. This indoor-to-outdoor transition substantially elevates both mechanical complexity and the severity of potential harm. While this section organizes the analysis across technical dynamics, perception data, risk modeling, ethical trade-offs, and regulatory governance, these dimensions directly address the six shared evaluation criteria established in Section III—specifically physical movement control, failure recovery, user autonomy, caregiver workload, and evidence maturity.

In everyday care and companionship settings, wheelchair pushing and navigating by humanoid robots is defined as a high risk scenario. This task not only imposes stringent requirements on the physical stability of a robot, but also heavily tests the reliability of its environmental perception and decision-making systems. This section will start with kinematic constraint theory, incorporate autonomous driving accident datasets, and deeply analyze major technical failure modes in this scenario.

### *A. Kinematic Theory of Wheelchair Pushing*

When a humanoid robot performs a wheelchair pushing task, the robot, the wheelchair and the older adult on the wheelchair together form a complex human robot wheelchair coupled dynamic system in which the core theoretical foundation of the motion control lies in the maintenance of the system’s dynamic balance.

First of all, the theories of the robot’s Center of Mass (COM) and Zero Moment Point (ZMP) are key to ensuring system stability against tipping. During free walking, the robot’s ZMP must remain within the support polygon. However, when the robot is making contact with and pushing the wheelchair, the interaction forces exerted by the arms could significantly alter the overall dynamic model. In outdoor or transitional environments - such as wheelchair ramps, sloped sidewalks, or uneven outdoor pavement - gravitational components along the incline and varying surface friction coefficients significantly affect stability. If the pushing force exerted by the robot exceeds the maximum static friction between wheels and the ground, or if the ground is sloped or uneven, the ZMP could shift outside the safety zone easily, causing the robot to fall or the wheelchair to lose control. The coupled system is shown in Fig. 2.

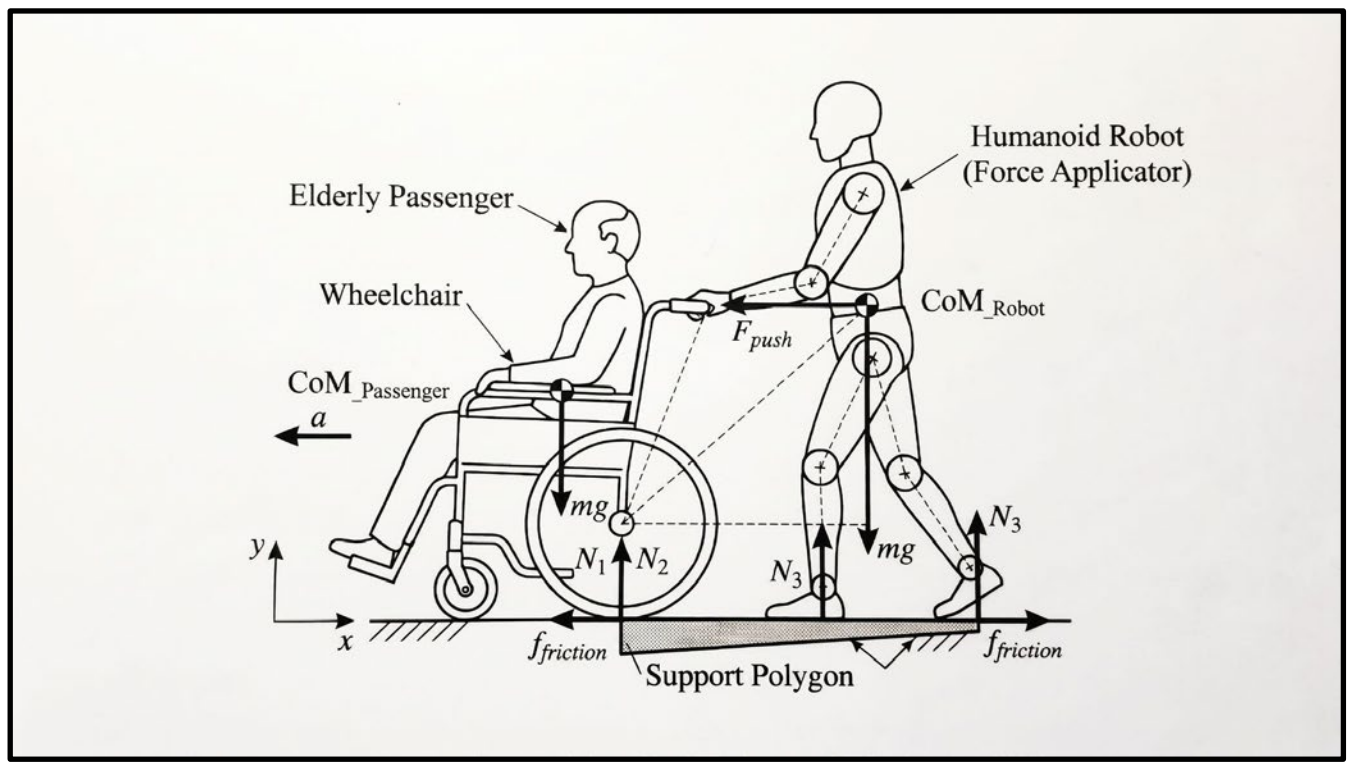

Fig. 2. Kinematic theory of wheelchair pushing

Secondly, acceleration and inertia constraints are critical for the older adult in wheelchairs. Older adults usually lack sufficient core muscle strength to counteract sudden inertia forces. If the robot generates excessive negative acceleration (i.e., Emergency Braking) when bypassing obstacles urgently, the front wheels of the wheelchair will act as a pivot point, and the system’s forward momentum may cause the wheelchair to tilt forward or overturn. Therefore, the theoretical formulation of this scenario not only requires the robot to plan its own steps, but also to calculate the maximum safe velocity and minimum braking distance under the coupled dynamic constraints.

## *B. Data of Perception Vulnerabilities and Classification Errors*

Having understood the physical theoretical boundary conditions, we need to analyze the technical triggers that drive the system beyond these safety boundaries. Given that current advanced humanoid robots share a similar perception technology stack with autonomous driving vehicles (such as LiDAR, depth cameras and radar), we could map out humanoid robots’ potential risks leveraging autonomous driving safety datasets.

According to the analysis of autonomous driving system disengagement reports and accident statistics, perception and classification errors comprise predominant technical failure mode, accounting for quite substantial proportion of reported accidents. In wheelchair pushing, indoor corridors already present visual clutter such as medical carts or walking aids; moving outdoors introduces far more severe perceptual challenges, including harsh natural glare, abrupt shadow transitions between buildings, rain-slicked surfaces, and low-contrast terrain hazards. Under conditions of low illumination or partial occlusion, the robots’ sensors are prone to sensor degradation, causing uncertainty in object classification. One classic case of cascading perception failure was the 2018 fatal crash of an Uber ATG autonomous test vehicle in Arizona [10]. The accident investigation revealed that the system’s classification module repeatedly switched between “Vehicle”, “Bicycle”, and “Unknown” in the six seconds before the crash [10] (see Table III). This oscillation in classification hindered predictive and planning modules from generating an appropriate avoidance solution, eventually leading to a fatal consequence. In an outdoor wheelchair-pushing scenario, if the perception system of a robot fails to accurately distinguish between a puddle of water and a downward step on the ground ahead in a fraction of a second, classification latency could similarly cause the wheelchair to fall.

In addition, dataset analysis reveals the long-tail problem faced by machine learning models. Given that most training data are collected in ideal and structured environments, when the robot encounters rare edge cases of the training dataset (such as a wheelchair wheel suddenly getting stuck in an elevator door gap), the system experiences a distributional shift, resulting in decision-making failures. Therefore, data analysis indicates that it is extremely difficult to prove the safety of robot applications by merely increasing regular testing mileage; for high risk scenarios involving long-tail data, conventional probabilistic and statistical verification methods have clear limitations.

TABLE III. SELECTED PARAMETERS RECORDED BY VEHICLE’S ADS [10]

| Time to Impact (seconds) | Speed (mph) | Classification and Path Prediction[a] | Vehicle and System Actions[b] |
| --- | --- | --- | --- |
| -9.9 | 35.1 | -- | Vehicle begins to accelerate from 35 mph in response to increased speed limit. |
| -5.8 | 44.1 | -- | Vehicle reaches 44 mph. |
| -5.6 | 44.3 | Classification: *Vehicle*—by radar<br>Path prediction: *None*; not on path of SUV | Radar makes first detection of pedestrian (classified as vehicle) and estimates speed. |
| -5.2 | 44.6 | Classification: *Other*—by lidar<br>Path prediction: *Static*; not on path of SUV | Lidar detects unknown object. Object is considered new, tracking history is unavailable, and velocity cannot be determined. ADS predicts object’s path as static. |
| -4.2 | 44.8 | Classification: *Vehicle*—by lidar<br>Path prediction: *Static*; not on path of SUV | Lidar classifies detected object as *vehicle*; this is a changed classification of object and without a tracking history. ADS predicts object’s path as static. |
| -3.9[c] | 44.8 | Classification: *Vehicle*—by lidar<br>Path prediction: Left through lane (next to SUV); not on path of SUV | Lidar retains classification *vehicle*. Based on tracking history and assigned goal, ADS predicts object’s path as traveling in left through lane. |
| -3.8 to -2.7 | 44.7 | Classification: alternates between *vehicle* and *other*—by lidar<br>Path prediction: alternates between *static* and left through lane; neither considered on path of SUV | Object’s classification alternates several times between *vehicle* and *other*. At each change, tracking history is unavailable; ADS predicts object’s path as static. When detected object’s classification remains same, ADS predicts path as traveling in left through lane. |
| -2.6 | 44.6 | Classification: *Bicycle*—by lidar<br>Path prediction: *Static*; not on path of SUV | Lidar classifies detected object as *bicycle*; this is a changed classification of object and object is without a tracking history. ADS predicts bicycle’s path as static. |
| -2.5 | 44.6 | Classification: *Bicycle*—by lidar<br>Path prediction: Left through lane (next to SUV); not on path of SUV | Lidar retains *bicycle* classification; based on tracking history and assigned goal, ADS predicts bicycle’s path as traveling in left through lane. |

## *C. Assessment Model and Information Decision Workflow*

To comprehensively evaluate the system reliability of humanoid robots in this high risk scenario of wheelchair pushing, this section will employ the classic risk assessment model from safety engineering to deconstruct threats and consequences, and accordingly establish a systematic information decision flow capable of handling high uncertainty.

### *1) Cross-domain Risk Assessment Methodology: Application of the Bow-tie Model*

When evaluating risks in complex automated systems, a purely engineering perspective is often limiting. Inspired by a comprehensive risk assessment framework in autonomous driving, we introduce the Bow-tie risk assessment model [11]. It can clearly connect the root causes of technical failures, intermediate critical safety events, and ultimate societal or physical impacts, forming a cross-domain visual evaluation system.

In the wheelchair-pushing scenario of this project, the central node of the Bow-tie model (i.e., the Top Event) is defined as the Critical Humanoid-Wheelchair Safety Event, such as the robot losing kinematic control of the wheelchair or encountering an irreversible collision risk [11]. Fig. 3 shows the bow-tie model.

- **Left Side: Threats and Preventive Barriers**

The triggering threats leading to the Top Event primarily concentrate at the technical failure level, including perception or classification error, sensor degradation or occlusion, software or system fault, and potential cybersecurity vulnerability. To prevent these threats from escalating into a Top Event, the system design must deploy multiple layers of preventive barriers. These include: the establishment of multiple sensor fusion and redundancy system to handle single-sensor blind spots; the definition of strict operational design domain (ODD) limits, which explicitly restrict the robot to push a wheelchair only within verified indoor routes and outdoor pathways with bounded gradients (e.g., $<5°$), dry surfaces, and adequate lighting conditions; and the development of conservative fallback logic to deal with system anomalies.

- **Right Side: Consequences and Mitigative Barriers**

Once a Top Event occurs, the resulting consequences would be devastating, encompassing not only wheelchair collisions and older adults’ injury or fatality, but also widespread public trust erosion and complex liability disputes. At this point, the system must rely on mitigative barriers to minimize damage. These mechanisms span physical-level emergency braking or safe stop maneuvers, algorithmic-level ethical protection of vulnerable road users, as well as post-incident reporting and software update review.

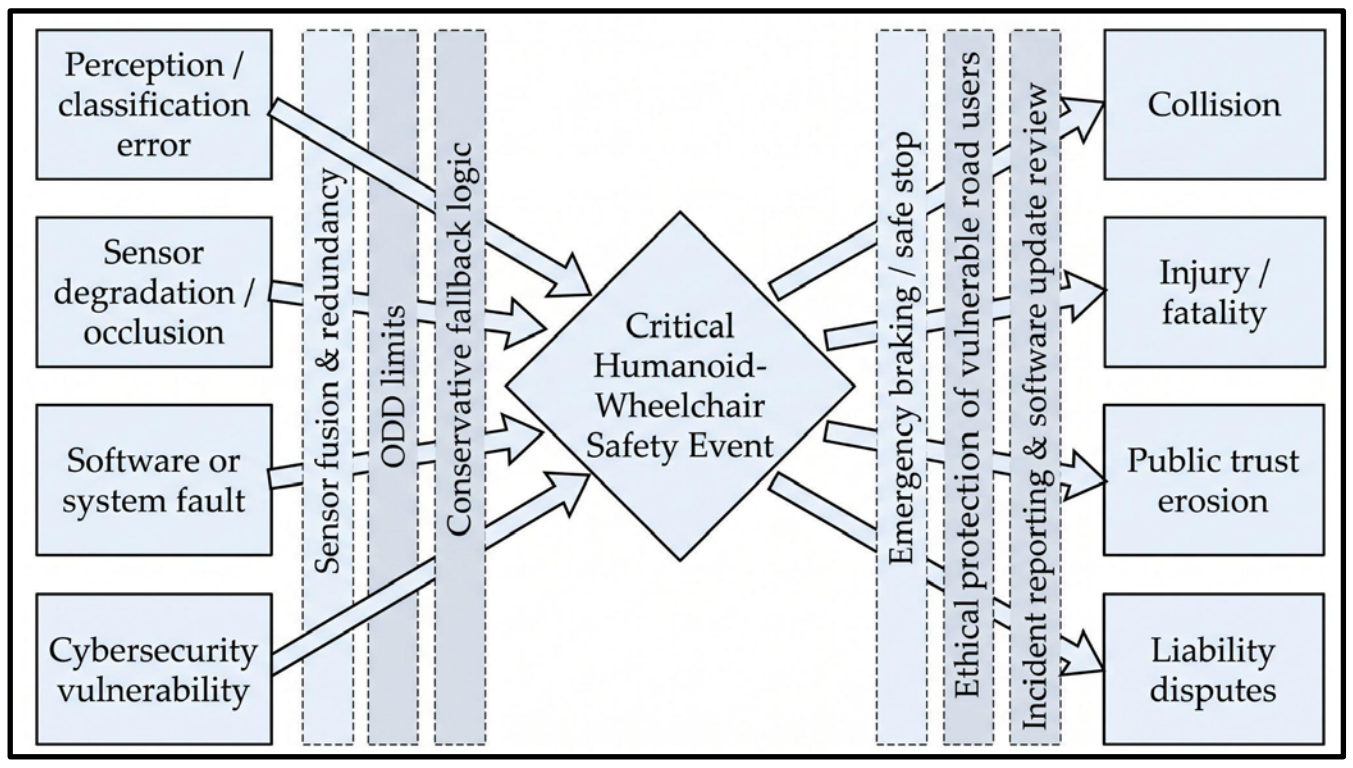

Fig. 3. Bow-tie model

### *2) Information Decision Workflow in High-Risk Scenarios*

Building on the risk framework provided by the Bow-tie model, we further construct the underlying information flow architecture for humanoid robots. This architecture is designed to ensure that the robot could make safe and reasonable decisions in complex, dynamic environments especially when encountering the edge cases characterized by extremely low classification confidence. The entire information processing workflow is a tightly integrated closed-loop system, structured into four core layers:

1) Environmental Perception Layer: Real-time capture of ambient geometric information and wheelchair force feedback using LiDAR, depth cameras, and tactile torque sensors.

2) Confidence Assessment Layer: This is the core of handling uncertainty. The system utilize a deep neural network (DNN) to classify and score perceived obstacles. Under the conditions of low illumination or partial occlusion, the system may fail to identify an object ahead as a passenger, a static obstacle or unknown hazard, resulting in a sharp drop in classification confidence.

3) Decision & Planning Layer: Generate action trajectories based on confidence scores. When the classification confidence remains high, the system proceeds smoothly along the planned trajectory; however, when the confidence drops below the pre-defined safety threshold, to mitigate the late response and near-collisions caused by delayed scene interpretation, the system would trigger mandatory fail-safe strategies.

4) Action Execution Layer: Convert commands from the planning layer into torque outputs for the each joint motor of the robot. When the fail-safe strategies are triggered, the execution layer would employ conservative fallback logic, perform gentle braking with acceleration limits (to prevent wheelchair’s tipping forward), enter a “safe stop” state, and wait for caregiver intervention and recovery or the clearance of environmental disturbance.

This proposed closed-loop workflow is intended to mitigate the risk of executing low-confidence commands, though its real-world reliability still requires empirical validation. Fig. 4 shows the proposed workflow.

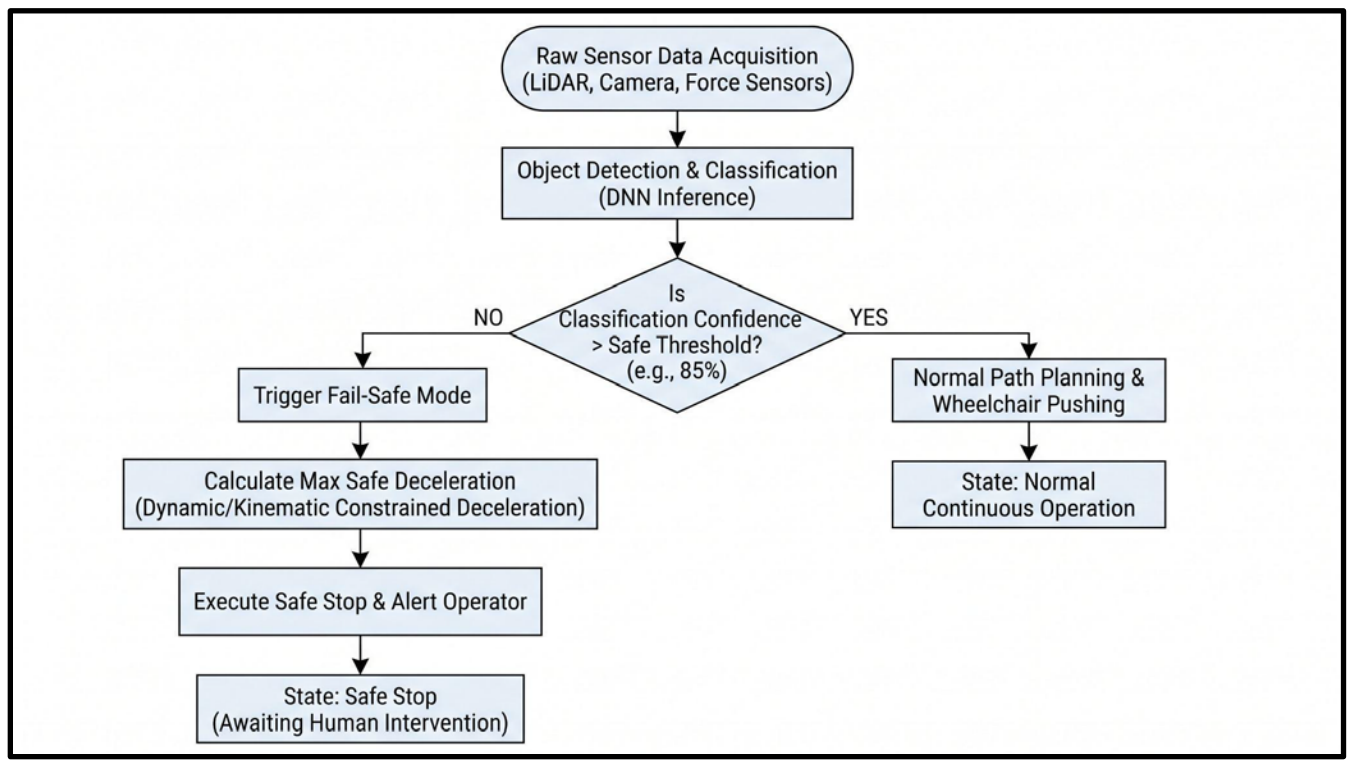

Fig. 4. Information decision workflow

## *D. Ethical and Societal Impacts*

In a high risk scenario of humanoid robots pushing wheelchairs, technical failures are often not merely an engineering issue, they also trigger profound ethical dilemmas and widespread societal impacts. Drawing upon algorithmic decision-making frameworks from the field of autonomous driving, we need to scrutinize the ethical logic embedded within robotic systems.

### *1) Theoretical Conflicts of Ethical Dilemmas*

When discussing ethical frameworks for robotics, academia often encounters trade-offs among different schools of moral philosophy. In the context of wheelchair pushing, this conflict primarily manifests between utilitarian approaches and Rawlsian (or fairness-based) approaches.

The core of utilitarianism lies in aggregate damage minimization. When the robot is pushing a wheelchair carrying an elderly passenger and several running children suddenly appear ahead, a utilitarian-based algorithm could choose an emergency swerve or a sudden braking to minimize harm to the majority. However, such a decision overlooks the physical vulnerability of the elderly passenger as the immense inertia generated by a sudden braking may easily throw them out of the wheelchair. In contrast, a Rawlsian (fairness-based) algorithm advocates prioritizing the protection of the most vulnerable road users. In the same situation, this principle requires the system to prioritize the absolute safety of the passenger in the wheelchair, even though it means the robot needs to adopt an extremely conservative avoidance strategy that may even slightly impede other able-body pedestrians.

Furthermore, extreme “trolley problem” scenarios are rare in daily operations. It is micro-ethical decisions that have more profound influence on systemic risk characteristics [12]. For instance, the default speed settings a wheelchair-pushing humanoid robot, following distance arrangements behind pedestrians ahead, and the degree of conservatism when yielding to pedestrians at intersections, etc. These seemingly purely technical engineering parameters are essentially moral choices about the degree of risk that different spatial users are willing to bear [12]. Table IV summarizes the ethical trade-offs.

### *2) Societal Impacts and Public Trust*

In addition, designing a globally unified ethical standard for medical companion robots is extremely difficult. According to global survey results from the MIT Moral Machine dataset, people from different cultural backgrounds exhibit significant differences in moral preferences regarding whether to prioritize protecting the elderly or the young [13]. Design flaws or technical failures in ethical algorithms not only inflict direct physical harm, but also result in far-reaching societal repercussions. According to the bow-tie risk assessment model, when humanoid robots fail to effectively fulfill ethical protections for vulnerable groups (such as older adults in wheelchairs), one of the direct consequences is severe public trust erosion.

Trust is the cornerstone of robotic systems for elderly care and companionship. If a system displays a disregard for the safety of the elderly in micro-ethical decision-making, or make risk-avoidance actions that violate human moral intuition when encountering long-tail edge-cases, such negative incidents could rapidly escalate at a societal level. Public trust erosion not only triggers intensive liability disputes, but also directly causes healthcare institutions and families to the reject such technology, thereby significantly delaying or hindering the large-scale deployment and application of humanoid robotic systems in elderly care and companionship.

TABLE IV. DECISION TRADE-OFF MATRIX OF ETHICAL FRAMEWORKS IN WHEELCHAIR PUSHING

Decision Trade-off Matrix of Ethical Frameworks in Wheelchair Pushing

| Ethical Framework | Core Principle | Application in Wheelchair Pushing | Public Acceptance | Computational Tractability |
| --- | --- | --- | --- | --- |
| Utilitarianism | Minimize total harm & maximize collective well-being. | May risk passenger comfort (e.g., sharp braking) to avoid hitting multiple pedestrians. | Medium-High (Supported by general crowd minimization preferences). | High (Can be modeled as mathematical cost-benefit optimization). |
| Deontology (Rule-Based) | Strict adherence to moral rules regardless of outcomes. | Follows rigid rules (e.g., "never deviate from the pathway"), even if avoiding a minor rule violation could prevent major harm. | Medium-Low (Public may reject rigidity in complex situations). | High (Easily translated into deterministic logic and conditional rules). |
| Rawlsian Fairness | Protect and prioritize the most vulnerable agent first. | Prioritizes wheelchair passenger’s safety & comfort absolutely, absolutely, adopting highly conservative movement. | High (Appeals to care-centered and human-dignity expectations). | Low-Medium (Contextual vulnerability assessment is computationally intensive). |

*Note: Trade-offs based on ethical evaluations of autonomous robotics in high-risk care scenarios.*

### *3) Dignity, Autonomy, and the "Warden" Effect*

In wheel-chair pushing scenarios, another profound socio-ethical challenge lies in elderly adults’ social acceptance and autonomy regarding humanoid robots. To ensure absolute safety during high-risk wheelchair pushing operations, the robot must keep vision and depth sensors active at all times to scan environments. However, such always-on sensing could easily make elderly wheelchair users feel like they are under surveillance, transforming the robot’s role in their eyes from a compassionate caregiver into a surveillance warden [14]. Such misalignment not only undermines older adults’ personal autonomy and dignity, but can also trigger strong psychological resistance. Therefore, in wheelchair-pushing ethical design, privacy by design must be implemented, returning travel autonomy to older adults by providing them with clear and interactive stop and pause controls.

### *4) Caregiver Coordination and the "Workload Paradox”*

Additionally, we must be cautious about the “workload paradox” at a system level when introducing humanoid robot into healthcare and elderly care institutions. Although the original intent of humanoid robot application is to mitigate severe caregiver shortage, if these robots stall or report errors frequently when navigating uneven outdoor terrain or crowded transitions, they could not only free up human labor, but drain caregivers’ energy back into system troubleshooting, operational training, and real-time supervision. Therefore, in this high-risk scenario, a clear human-in-the-loop collaborative mechanism must be established: the humanoid robot should only provide constrained physical support (routine assistance), once sensor confidence drops (such as when encountering very narrow aisles), the system should stop immediately and call for a manual takeover by a caregiver. This technology should be strictly confined to an assistive role, ensuring that human caregivers always retain ultimate judgement, and provide genuine emotional care and connection that robots can never replace.

## *E. Policy Frameworks and Future Trends*

### *1) Policy Frameworks and Liability Allocation*

In humanoid robots wheelchair-pushing scenario, the core regulatory pain point lies in defining the liability model. Drawing upon the regulation evolution in autonomous driving, the liability allocation serves as the focal point of major divergence among national policies. If a robot injures an old passenger during wheelchair pushing because of technical malfunction (such as perception failure or improper emergency braking), existing product liability frameworks will face major challenges: should liability be allocated to the robot manufacturer, the software developer, the venue operator or the onsite caregiving facility?

To eliminate this regulatory ambiguity, we could draw upon the architectural innovation in the UK’s Automated Vehicle Act by establishing the concept of an Authorized Self-Driving Entity. In the elderly care and companionship sector, regulatory authorities could set up an Authorized Care Entity to act as a unified legal liability bearer, coordinating and resolving tort liability disputes involving multiple parties. Furthermore, as advocated in autonomous driving data governance, a mandatory incident and disengagement reporting mechanism must be incorporated into regulations to build up an evidence-based regulatory framework. Table V compares the policy frameworks.

The innovative concept of an “Authorized Entity” in UK regulations provides a promising governance paradigm for resolving the liability dilemmas in high-risk medical scenarios, such as humanoid robots push wheelchairs.

In the traditional US model, if a wheelchair tipping accident occurs, victims often face the difficult burden of proof between complex “Product Liability” (suing the robot manufacturer) and “Tort” law (suing the host hospital or the on-duty caregiver). By adopting the UK model, legislators could mandate that medical institutions or the third-party service providers introducing these robots register as an “Authorized Care Entity”. When a technical failure causes harm, this entity would serve as the primary and unified bearer of liability. This approach not only eliminates the shifting of blame caused by multi-party involvement (hardware manufacturers, software algorithm teams, care institutions, and operating caregivers), but also significantly lowers the legal threshold for elderly patients to defend their rights, thereby enhancing public trust in medical robots.

TABLE V. POLICY FRAMEWORKS AND LIABILITY ALLOCATION

| Dimension | United States | European Union | China | United Kingdom |
| --- | --- | --- | --- | --- |
| Primary Legislation | No federal law; state patchwork | EU AI Act + UNECE R157 | National Innovation Plan; pilot zone rules | Automated Vehicles Act 2024 |
| Liability Model | Product liability + state tort | Manufacturer at Level 3+ | Operator/platform in zones | Authorized Entity |
| Ethical Framework | No binding requirements | Ethics-by-design | State guidance | No value-of-life hierarchy |

### *2) Future Trends and Deployment Paths*

To address the long-tail problem of perceptual gap and complex dynamic environments, the future trends of humanoid robots’ technologies will inevitably shift toward IoT coordination. Through real-time data exchange between robots and smart hospital or senior care infrastructure (such as intelligent access control systems and location-broadcasting IoT wheelchairs), vision blind spots could be significantly eliminated. However, it requires systems to allocate greater resources to deal with the resulting expansion of the cybersecurity attack surface.

Regarding the commercial deployment and social adoption, the system must adhere to a gate-based path to adoption. The deployment of robots should not happen overnight, but rather proceed in three phases: first, conducting supervised pilots in care homes; second, after establishing certified contact safety and clear liability frameworks, expanding to assistive living facilities to provide limited physical assistance; and finally, entering private homes for comprehensive care and companionship only after cost-effectiveness is proven and privacy-by-design measures are fully in place.

## *F. Summary of high-risk wheelchair pushing scenario*

In conclusion, the high-risk application of humanoid robots pushing a wheelchair in daily care cannot be evaluated or addressed from a single technical perspective. As illustrated by the Bow-tie risk assessment model, technical threats, ethical safeguards and regulatory controls must be incorporated into a cohesive sociotechnical system.

The greatest advantage of robots lie in their routine repeatability, which can effectively assist in completing physical tasks. However, judgement in exceptions in high risk edge cases, moral accountability, and interpersonal emotional reciprocity still remain the irreplaceable core strengths of human caregivers. Therefore, future modes of intelligent care should adhere to human-led care approach: robots should be designed as supportive tools, while human caregivers must always retain the supreme decision-making power and be responsible for final quality of caregiving.

# VI. COMPARATIVE FINDINGS AND DISCUSSION

## *A. Comparative Findings*

The two scenarios share a care goal: helping an older adult reach a chosen destination without making the service itself an obstacle to autonomy or human contact. They differ, however, in the kind of support the robot supplies and the possible consequences of error. Scenario A provides guidance while the older adult remains physically independent; its difficulties include person-tracking loss, crowding, inappropriate movement and delayed staff response. Scenario B transfers force through a wheelchair carrying a passenger, so a perception, braking or balance failure can also threaten the passenger's physical stability. These differences make it inappropriate to infer the readiness of one service from progress on the other. Table VI summarizes the comparison.

TABLE VI. COMPARISON USING THE SHARED EVALUATION DIMENSIONS

| Dimension | Scenario A: indoor accompaniment | Scenario B: indoor to outdoor wheelchair pushing |
| --- | --- | --- |
| Care needs and control over movement | Guides a person who walks independently; the person directs pace, destination and stops. | Physically propels an occupied wheelchair; the passenger must retain meaningful direction and stop controls. |
| Safety failure modes and human intervention | Tracking loss, crowding, wrong-person following and delayed assistance are central risks. | Contact forces, braking, tipping, terrain and collision risks add potentially severe physical consequences. |
| Autonomy, consent and dignity | Needs accessible pause, refusal and route-change options without penalizing social interaction. | Needs continuing consent to physical movement, comprehensible restrictions and reliable human takeover. |
| Privacy, equity and social impact | Navigation and optional conversation may expose routines; inaccessible interfaces can exclude users. | Continuous environmental sensing and a perceived surveillance role are concerns, alongside equitable access. |
| Caregiver workload and cost | May reduce continuous escorting but adds setup, monitoring and occasional rescue tasks. | Likely needs specialized oversight, fault recovery, equipment checks and greater safety investment. |
| Technical maturity and strength of evidence | Component studies exist, but not proof of an unsupervised end-to-end care service. | Indoor prototype work exists, but does not validate unsupervised outdoor passenger transport. |

Note. This is a qualitative synthesis of the two proposed scenarios, not a comparison of measured outcomes from a common experiment.

## *B. Safety, Recovery and Evidence Strength*

The evidence is stronger for individual elements of indoor guidance than for a complete, dependable care service. Studies of human-aware navigation, accompaniment control and robot-guided walking establish relevant technical possibilities, but their platforms, populations and settings differ from the proposed Scenario A deployment [4], [5], [6], [7]. Scenario A would still require end-to-end testing of tracking loss, mistaken identity, uncertain instructions, narrow passages, pauses and requests for help. A controlled stop is not enough if the older adult remains stranded, misses an activity or cannot obtain the assistance promised by the service.

Scenario B presents a more demanding validation problem because the robot, wheelchair and passenger form a mechanically coupled system. Safe motion must account for contact forces, braking and acceleration, slopes, surface conditions and the possibility of an obstacle appearing unexpectedly. The HoLLiECares project demonstrates development work on wheelchair maneuvering and also reports limitations of a physical prototype; it is not a field validation of autonomous outdoor transport [8]. The autonomous-vehicle incident discussed in Section V illustrates how perception uncertainty and weak system-level safeguards can have serious consequences, but it is an analogy rather than evidence of a wheelchair-robot accident [10]. These distinctions support more conservative operating boundaries and a higher evidence threshold for Scenario B.

## *C. Autonomy, Privacy and Effects on Care*

For both scenarios, autonomy depends on practical control over the journey. Older adults need to understand the robot's role, choose where to go, request a pause, alter a plan and decline assistance without losing reasonable access to activities. In Scenario A, a stop to talk with a friend should be accommodated as an ordinary social choice. In Scenario B, consent also concerns being physically moved and the conditions under which the robot may brake, wait or transfer control to a human. These are reasons to design for continuing consent and usable alternatives rather than treating an initial agreement as unlimited permission [2], [3].

Privacy and dignity also have operational consequences. Indoor guidance may reveal routes, daily routines and incidental conversations; wheelchair pushing may require sustained sensing of the environment and the passenger. The latter can increase the risk that assistance is experienced as surveillance or control. Research on older adults' interpretations of socially assistive robots describes a possible 'Warden' role, which reinforces the need to test users' perceptions instead of assuming that greater monitoring always feels protective [14]. Neither system should displace meaningful human contact merely because a journey can be automated. The evaluation should therefore include activity participation, preferences, refusals, access for people who cannot use the robot and the quality of continuing human support.

## *D. Caregiver Workload, Cost and Deployment Implications*

A robot that reduces continuous accompaniment may still generate work in preparation, supervision, fault recovery and maintenance. Scenario A could shift staff effort from walking with a person to answering intermittent calls; Scenario B may require more specialized oversight, manual takeovers and equipment inspection. A systematic review identifies caregiver workload and interactions as important outcomes of social-robot use, but this research contains no direct staff-time or cost-effectiveness measurements for either proposed configuration [1]. Claims of staffing savings would therefore be premature. For both scenarios, the cost assessment should include upfront capital costs, such as purchasing and installing the robot and making any necessary facility changes, as well as ongoing costs for training, maintenance and staff support. These costs should be considered alongside service availability, access to activities and user experience.

These findings suggest a staged and conditional approach. For Scenario A, the next step would be controlled testing on approved indoor routes, followed by a supervised study with older adults and a comparison against appropriate human accompaniment and simpler mobile guidance. Before any passenger-facing trial of Scenario B, the coupled robot-wheelchair system would need rigorous mechanical and fault testing, explicit operating limits, verified emergency responses and a readily available human takeover procedure. Safety requirements for personal care robots provide relevant design context, but compliance claims and operating permissions would require separate assessment [9]. Both scenarios should specify who can suspend the service, who responds to alerts and how incidents, near misses and service failures are reviewed. The strongest evidence of success would be safe and respectful access to chosen activities under realistic interruptions—not merely a robot completing its planned route.

## VII. Conclusion

This study finds that humanoid mobility assistance should be judged as a complete care service rather than as an isolated technical demonstration. Scenario A has a plausible role in improving access to chosen indoor activities, provided that its operating area is constrained, user control is dependable and staff can respond when guidance breaks down. Scenario B carries substantially greater physical risk because the robot moves an occupied wheelchair across changing route conditions. The literature reviewed here does not justify treating autonomous outdoor wheelchair pushing as a ready or proven care application.

The comparison also shows that safety and autonomy cannot be evaluated separately. A robot may avoid collision yet still undermine care if it ignores a request to pause, leaves a person waiting without help, collects unnecessary information or makes refusing the service impractical. Both designs therefore require continuing consent, accessible controls, privacy protections, equitable alternatives and clearly assigned responsibilities. Human caregivers remain necessary for judgement, physical intervention and relationships that cannot be reduced to completing a journey.

Future work should proceed through fault testing, small supervised trials and comparisons with human assistance and less complex robotic options. These evaluations should report interruptions, recovery time, participant choices, access to activities, user and caregiver experiences, service availability and total costs. Evidence about such outcomes would make it possible to decide whether humanoid form and functionality provide benefits that justify their added complexity. Until that evidence exists, the defensible direction is human-led care supported by robots within explicitly tested and reviewable limits.

## Appendix

The following videos were created using generative AI to visualize the proposed concepts and illustrate potential real-world applications:

Humanoid robot indoor accompaniment scenarios: https://youtu.be/C4ayqg_2RH0

Humanoid robot wheelchair pushing scenarios: https://www.youtube.com/watch?v=G4OEtyvu52s

## References

[1] B. Fan, V. W. Lou, and Y. Huang, “Social robots in elderly care: A systematic review of the effectiveness on formal and informal caregivers,” *Int. J. Soc. Robot.*, vol. 18, Art. no. 60, 2026, doi: 10.1007/s12369-026-01396-w.

[2] A. van Wynsberghe, “Designing robots for care: Care centered value-sensitive design,” *Sci. Eng. Ethics*, vol. 19, no. 2, pp. 407–433, 2013, doi: 10.1007/s11948-011-9343-6.

[3] A. Sharkey and N. Sharkey, “Granny and the robots: Ethical issues in robot care for the elderly,” *Ethics Inf. Technol.*, vol. 14, no. 1, pp. 27–40, 2012, doi: 10.1007/s10676-010-9234-6.

[4] T. Kruse, A. K. Pandey, R. Alami, and A. Kirsch, “Human-aware robot navigation: A survey,” *Robot. Auton. Syst.*, vol. 61, no. 12, pp. 1726–1743, 2013, doi: 10.1016/j.robot.2013.05.007.

[5] G. Ferrer, A. Garrell Zulueta, F. Herrero Cotarelo, and A. Sanfeliu, “Robot social-aware navigation framework to accompany people walking side-by-side,” *Auton. Robot.*, vol. 41, no. 4, pp. 775–793, 2017, doi: 10.1007/s10514-016-9584-y.

[6] H.-K. Wu, P.-Y. Chen, H.-Y. Wu, and C.-H. Yu, “User local coordinate-based accompanying robot for human natural movement of daily life,” *Sensors*, vol. 21, no. 11, Art. no. 3889, 2021, doi: 10.3390/s21113889.

[7] Q. Zhao et al., “Gait monitoring for older adults during guided walking: An integrated assistive robot and wearable sensor approach,” *Wearable Technol.*, vol. 3, Art. no. e28, 2022, doi: 10.1017/wtc.2022.23.

[8] J. Schneider et al., “HoLLiECares—Development of a multi-functional robot for professional care,” *Front. Robot. AI*, vol. 11, Art. no. 1325143, 2024, doi: 10.3389/frobt.2024.1325143.

[9] International Organization for Standardization, *Robots and robotic devices—Safety requirements for personal care robots*, ISO 13482:2014, 2014. [Online]. Available: https://www.iso.org/standard/53820.html

[10] National Transportation Safety Board, “Collision between vehicle controlled by developmental automated driving system and pedestrian, Tempe, Arizona, March 18, 2018,” Washington, DC, USA, Highway Accident Rep. NTSB/HAR-19/03, 2019. [Online]. Available: https://www.ntsb.gov/investigations/AccidentReports/Reports/HAR1903.pdf

[11] A. de Ruijter and F. Guldenmund, “The bowtie method: A review,” *Saf. Sci.*, vol. 88, pp. 211–218, 2016, doi: 10.1016/j.ssci.2016.03.001.

[12] P. Lin, “Why ethics matters for autonomous cars,” in *Autonomous Driving: Technical, Legal and Social Aspects*, M. Maurer, J. C. Gerdes, B. Lenz, and H. Winner, Eds. Berlin, Germany: Springer, 2016, pp. 69–85, doi: 10.1007/978-3-662-48847-8_4.

[13] E. Awad et al., “The Moral Machine experiment,” *Nature*, vol. 563, no. 7729, pp. 59–64, 2018, doi: 10.1038/s41586-018-0637-6.

[14] L. Pemberton, N. Mehandjiev, and M. Carter, “The tool, the pet, the carer & the warden: A conceptual framework of how older adults perceive socially assistive robots,” *Inf. Syst. Front.*, vol. 28, no. 3, pp. 1039–1059, 2026, doi: 10.1007/s10796-026-10699-2.